\documentclass[journal]{IEEEtran}
\usepackage[utf8]{inputenc}
\usepackage[T1]{fontenc}
\usepackage{amsmath,amssymb,amsthm}
\usepackage{graphicx}
\usepackage{booktabs}
\usepackage{multirow}
\usepackage{array}
\usepackage[table]{xcolor}
\usepackage{microtype}
\usepackage{cite}
\usepackage{url}
\usepackage[hidelinks]{hyperref}

\newcommand{\method}{CoMPASS}
\newcommand{\Rsum}{\mathrm{Rsum}}
\newcommand{\cosm}{\widehat{\cos}}
\newcommand{\calC}{\mathcal{C}}
\newcommand{\ones}{\mathbf{1}}
\definecolor{ourblue}{HTML}{E6EFF8}
\definecolor{ctrltint}{HTML}{FBF1E6}
\newtheorem{proposition}{Proposition}

\makeatletter
\g@addto@macro\normalsize{\setlength{\abovedisplayskip}{4pt plus 1pt minus 1pt}\setlength{\belowdisplayskip}{4pt plus 1pt minus 1pt}\setlength{\abovedisplayshortskip}{2pt}\setlength{\belowdisplayshortskip}{2pt}}
\makeatother
\renewcommand{\arraystretch}{0.9}

\hypersetup{pdftitle={Counterfactual Sparse Matching for Shift-Robust Retrieval in Camera Networks},pdfauthor={Guangyuan Dong, Jiaxin Zhang, Zihao Li, Fei Shen, Sami Dhahbi, Bouthaina Dammak, Yu Wang, Lei Liu, Zepeng Chen, Xuehao Zhou, Zhen Tian, Yizhen Li, Bingchen Liu, Zhengshan Wang, Han Sai}}
\begin{document}

\title{Counterfactual Sparse Matching for Shift-Robust Retrieval in Camera Networks}

\author{Guangyuan~Dong$^{\dagger}$, Jiaxin~Zhang$^{\dagger}$, Zihao~Li$^{\dagger}$, Fei~Shen$^{*}$, Sami~Dhahbi, Bouthaina~Dammak, Yu~Wang,\\
Lei~Liu, Zepeng~Chen, Xuehao~Zhou, Zhen~Tian, Yizhen~Li, Bingchen~Liu, Zhengshan~Wang, and~Han~Sai$^{*}$\\[5pt]
{\small $^{\dagger}$These authors contributed equally as co-first authors.\qquad $^{*}$Corresponding authors.}%
\thanks{This work was supported by Princess Nourah bint Abdulrahman \mbox{University} Researchers Supporting Project number (PNURSP2026R847), Princess Nourah bint Abdulrahman University, Riyadh, Saudi Arabia. Additional support came from the Deanship of Scientific Research at King Khalid University through its Large Group Research Project under Grant~\mbox{RGP2/601/46} and from the General Program of the National Natural Science Foundation of China under Grant~82673960. Zihao~Li and Guangyuan~Dong are the project leads.}%
\thanks{\textcopyright~2026 IEEE.  Personal use of this material is permitted.  Permission from IEEE must be obtained for all other uses, in any current or future media, including reprinting/republishing this material for advertising or promotional purposes, creating new collective works, for resale or redistribution to servers or lists, or reuse of any copyrighted component of this work in other works.}%
}
\maketitle

\begin{abstract}
Visual sensing in the Internet of Things runs through retrieval: a frozen vision--language embedding recalls candidate camera frames for a text query or an automatic alert, and a reranker orders them. The reranker confuses images that share a scene and differ in one relation, and mistakes a change of illumination, camera, or sensor for a change of event, because a dense similarity sums evidence over every embedding coordinate and the environment occupies more of them than the event. We propose \method{}, a reranker trained with paired interventions: environment twins, from synchronized cameras and validated image edits, hold the event fixed and change the environment; event twins do the reverse. Two twin objectives supply the robustness to environment shift, prototype-routed sparse supports make the scorer cacheable and enlarge that robustness, and an interventional margin with deferral turns the score into an alert decision solved as a constrained programme. Across traffic and multiview camera networks with held-out colour and thermal cameras, other sites, real adverse weather, and million-frame galleries, \method{} gains most where the environment shifts: at thresholds fixed on validation it lowers the false-alert rate on shifted cameras from 22.3\% to 13.5\%, at 46\,ms per query from an 8\,KB cache on a Jetson Orin NX. Applied unchanged to cervical cytology, where stain and optics stand in for weather and sensor, the recipe transfers across datasets.
\end{abstract}

\begin{IEEEkeywords}
Visual Internet of Things, camera networks, counterfactual learning, intervention-aware training, multimodal retrieval, edge intelligence, medical AI, cervical cytology.
\end{IEEEkeywords}

\IEEEpeerreviewmaketitle

\section{Introduction}
\IEEEPARstart{C}{ameras} are the most numerous sensors of the Internet of Things, and a city watches almost none of them. Edge nodes filter, track, and summarize what thousands of cameras stream~\cite{zhou2021multitarget,neff2020revamp2t,wang2023edgeassisted,hussain2021multiview}, flag anomalous behaviour~\cite{guo2021anomaly}, and increasingly run vision--language models that let operators query the archive in words~\cite{sharshar2025vlmedge}. Natural language is becoming a general interface between human operators and intelligent systems~\cite{zhang2023large}, and a query such as ``a person loads a vehicle through the trunk'' recalls a few hundred candidate frames through a frozen embedding~\cite{radford2021clip,meng2025vlm2vecv2} and a reranker orders them; the same cascade verifies automatic alerts, so every downstream decision, including interactive decisions among multiple vehicles~\cite{zheng2025mean, zheng2025enhanced}, is only as good as a ranking.

\begin{figure*}[t]
\centering
\includegraphics[width=0.90\textwidth]{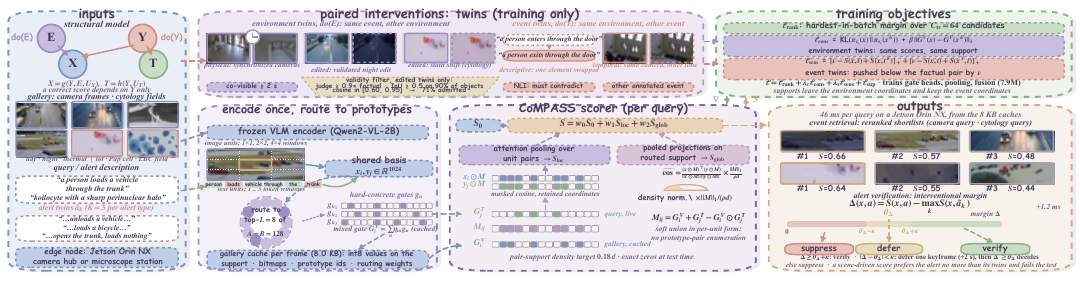}
\caption{System overview. Inputs (left): frames and cytology fields, query or alert descriptions with their twins, the structural model. Per image: units routed to prototypes form cached mixed gates. Per query: soft union, density-normalized masked cosine, pooling, fusion with $S_0$. Outputs (right): reranked shortlists and the suppress/defer/verify decision, band $\theta_\Delta\pm\kappa$. Top: twin sources and objectives. Images: MEVA~\cite{corona2021meva}, UA-DETRAC~\cite{wen2020detrac}, SIPaKMeD~\cite{plissiti2018sipakmed}, LBC~\cite{hussain2020lbc}.}
\label{fig:framework}
\end{figure*}

That ranking fails in two ways. The images that compete for the top rank share a scene and differ in one detail, and minimal-edit benchmarks show that contrastive vision--language models behave like bags of words on relations, attributes, and order~\cite{yuksekgonul2023aro}. And night follows day, a thermal camera replaces a colour one~\cite{liu2025porsche}, and scores drift although the event does not. Both failures have one cause: a dense similarity sums evidence over every embedding coordinate, and the coordinates that describe the environment outnumber the few that describe the event. Within one camera the two co-vary, so correlational training cannot separate them; interventions can, as causal analysis of IoT data has shown~\cite{sahoh2022causalai,zeng2025causaltransformer,duan2024causaltrajectory}, and we realize them as \emph{twins} that change one factor and fix the other. The structure is not peculiar to street cameras: in many sensing settings, there is a described content and an unnamed environment, as in medical microscopy~\cite{gao2025medical}, where the environment is staining, tissue preparation, and optics rather than weather and illumination.

The problem, formalized in Section~\ref{sec:model}, is therefore to learn a reranking score on a frozen embedding that ignores the environment yet separates events differing in one relation, fits a per-frame edge cache, and supports an alert decision whose recall and deferral hold under shift. Existing methods solve parts of it: local-interaction rerankers~\cite{khattab2020colbert,zhang2022naaf,ma2024dias} cache well but learn correlationally, cross-encoders~\cite{li2023blip2,lin2024vqascore} need seconds per query and a 900\,KB cache per frame, invariance methods~\cite{arjovsky2019irm,ganin2016dann,kaushik2020cad} recover little under sensor shift, and none provides such a decision rule. \method{} (Counterfactual Matching with Prototype-routed Sparse Supports) meets these requirements by building the twins into a reranker in two parts. The twin objectives carry the robustness: environment twins must receive the same scores on the same coordinates, event twins must be separated by a margin, and they already supply most of the shift-dependent gain on a dense reranker. The sparse supports make that robustness deployable and larger: image regions and description tokens are routed to prototypes, each owning a sparse gate over a shared basis, so a pair is compared only on the coordinates its prototypes select, cacheable per frame. At decision time an interventional margin, the alert score minus the best event-twin score, replaces the raw score, and a low margin defers by one frame. We contribute an interventional account of why dense similarities drift under shift, with a twin recipe and a measurement of how far its premise holds; a cacheable sparse-support reranker and an alert rule solved as a constrained programme, measured on a Jetson-class node; and an evaluation against eighteen external systems and our controlled variants on disjoint sessions, identities, cameras, and sites, real adverse scenes, million-frame galleries, a two-node deployment, and a second sensing setting.

\section{Related Work}
\textbf{Retrieval and query systems for visual IoT.} Retrieval over the frames that edge analytics retains~\cite{neff2020revamp2t,wang2023edgeassisted,hussain2021multiview} has moved to natural language, with CityFlow-NL~\cite{feng2021cityflownl} for vehicles across a city and MEVA~\cite{corona2021meva} for activities under synchronized multiview, multimodal cameras. Focus~\cite{hsieh2018focus} builds cheap per-frame indices at ingest and defers expensive models to the query. Prior work has examined query scheduling for edge video analytics~\cite{lin2024queryscheduling}, cross-modal retrieval in IoT~\cite{li2025lp2cr}, and collaborative multi-node inference~\cite{zhang2025edgeshard}; our per-frame cache is such an index for an open query vocabulary.

\textbf{Rerankers and sparse cross-modal retrieval.} Image--text matching methods address unequal semantic detail by balancing the two modalities~\cite{xu2026lever} or supplementing the less informative one~\cite{dong2026rebalanceretrieveclosedloopsemantic}. Rerankers of the dual-encoder shortlist recover part of the compositional loss through local interaction~\cite{khattab2020colbert,zhang2022naaf,ma2024dias} or a cross-encoder~\cite{li2023blip2,lin2024vqascore}, accurate but slow; ours keeps the cacheable form of local interaction and changes what it compares. We compare against residual-compressed late interaction~\cite{santhanam2022plaid} at an equal cache; we sparsify the comparison, not the representation. The nearest priors on \emph{where} to compare are the conditional similarity network~\cite{veit2017csn}, one fixed mask per notion of similarity, and DIAS~\cite{ma2024dias}, which aligns dimensions once for all pairs; our masks are selected per prototype pair and trained by interventions.

\textbf{Causal and invariant learning.} Invariance across environments is the classical route to causation: IRM~\cite{arjovsky2019irm} seeks predictors that hold across environments, DANN~\cite{ganin2016dann} removes environment information, CAD~\cite{kaushik2020cad} edits inputs to change the label, and linear concept erasure~\cite{belrose2023leace} removes a subspace in closed form; all four are baselines. Cause--effect decompositions debias answering models~\cite{niu2021cfvqa}; we apply this logic to a matching score, constraining its \emph{support}, not an embedding.

\section{System Model and Problem}
\label{sec:model}
A network of $N$ cameras streams keyframes to edge nodes that encode each frame once with a frozen vision--language backbone and keep a pooled embedding and a compact cache per frame; a microscope streaming fields to a screening station is the same system. \emph{Event retrieval} returns images showing what a description $T$ describes; \emph{alert verification} decides whether a flagged frame $X$ shows an alert description $a$. Both share a cascade: a first stage shortlists $C=|\calC|$ candidates $\calC$ by the pooled-embedding cosine $S_0$, and a reranker rescores them.

Let $Y$ denote the \emph{described content} of an image, participants, attributes, and relations, or the cell morphology, with any condition the description names, and $E$ the \emph{unnamed} environment: illumination, weather, viewpoint and sensor, stain and optics, codec. A frame and a description arise as $X=g(Y,E,U_X)$ and $T=h(Y,U_T)$ with exogenous noise $U$; this generative account defines the target and the training signal, not an identifiability result. A score $S(X,T)$ is \emph{correct} when it depends on $X$ only through $Y$: for every environment $e$ under which $Y$ remains identifiable from $g(Y,e,U_X)$, $S(g(Y,e,U_X),T)$ is constant in $e$, and for contents $y\neq y'$ with $T$ describing $y$, $S(g(y,E,U_X),T)>S(g(y',E,U_X),T)$; a thermal sensor removes colour, so our thermal queries name none. An \emph{environment twin} of an image $x$ with content $y$ is an image $x^E=g(y,e',U_X)$ under another environment; an \emph{event twin} keeps the environment and changes the content, in the description ($t^Y$) or in a frame of the same camera at another instant ($x^Y$). Physical twins, one activity instance seen at one instant by two sensors, are counterfactual pairs in the unit-level sense; edited and descriptive twins approximate them and inherit the editor's imperfections, which the checks of Section~\ref{sec:twins} bound but do not remove. An alert description $a$ comes with $K$ descriptive twins $\{\tilde a_k\}$ that share its participants in another configuration.

\textbf{Problem statement.} Training frames and twins cover a set of training environments; tests use cameras, sensors, sites, and conditions outside it. Given the frozen backbone, we seek (P1) a reranking score that approaches correctness on these unseen environments; (P2) a rule that raises, defers, or suppresses each flagged frame to minimize the false-alert rate at a target recall, with bounded deferral, under the same shift; and (P3) both within an edge node's latency and energy budget, from a compact per-frame cache (Section~\ref{sec:exp}). Twins and sparse supports (Section~\ref{sec:method}) address (P1) and (P3), the margin decision (Section~\ref{sec:decision}) (P2).

\section{Method}
\label{sec:method}
\subsection{Prototype-Routed Sparse Supports}
The frozen backbone yields visual units $\{r_i\}_{i=1}^{n_v}$ and textual units $\{t_j\}_{j=1}^{n_t}$: the final-layer tokens of its vision encoder, before the token merger, at a fixed $448{\times}448$ input (aspect-preserving letterbox, nothing cropped), pooled over $1{\times}$, $2{\times}$, and $4{\times}$ windows (the \emph{multiscale lift}), and one- to three-token text windows, at most 32 per modality by attention mass, projected into one $\ell_2$-normalized basis of dimension $d=1024$, $x_i=\ell_2(W_Vr_i+b_V)$ and $y_j=\ell_2(W_Tt_j+b_T)$. The projections $W_V,W_T$ (3.1M parameters) are fitted by contrastive alignment and frozen, shared by all rerankers outside the 7.9M budget.

\textbf{Prototype memory and gates.} Spherical $k$-means on the projected training split yields $A$ visual and $B$ textual prototypes $p^V_u,p^T_v\in\mathbb{R}^d$ ($A=B=128$). A visual unit is routed by $\varphi^V_{iu}\propto\exp((p^V_u)^{\top}x_i/\tau_p)$, truncated to its top-$L$ prototypes $\mathcal{U}_i$ and renormalized to weights $\eta^V_{iu}$; textual units are routed symmetrically to $\mathcal{V}_j$ with weights $\eta^T_{jv}$ ($L=8$, $\tau_p=0.1$). Each visual prototype owns a sparse gate $g^V_u\in[0,1]^d$ (textual ones $g^T_v$), a hard-concrete relaxation~\cite{louizos2018hardconcrete} (temperature $2/3$, stretch $[-0.1,1.1]$; exact zeros at test time) of logits $\alpha^V_u=f([p^V_u;\mu^V_u;p^V_u\odot\mu^V_u])$, where $\mu^V_u$ is the mean training feature routed to $u$ and $f$ a two-layer head shared within a modality. Prototypes and routing are thus fixed by the frozen projection and a gate is a constant per prototype, so a unit's support is a convex combination of eight of 256 constant masks; training learns the masks through $f$, which holds 7.4M of the 7.9M parameters. Routing is sharp (the top prototype carries $0.91$ of a unit's weight on average), so a test-time support is close to one prototype's gate and lower-ranked prototypes matter mainly in training, where the soft union passes gradient to every routed gate; it is also stable, a unit and its environment twin keeping their top prototype in 93\% of edited, 95\% of viewpoint, and 78\% of colour--thermal pairs. A support penalty $\ell_{\mathrm{sup}}$ (weight $0.05$) holds the mean pair-support density $\|M_{ij}\|_1/d$ at a target $\rho=0.18$ through a squared deviation (each gate then has 102 nonzero coordinates, density about $0.10$) and penalizes overlap between gates of one modality. \textbf{Soft union in per-unit form.} For a prototype pair $(u,v)$ the pair support is the probabilistic union $m_{uv}=\ones-(\ones-g^V_u)\odot(\ones-g^T_v)$; because the routing weights sum to one, the weighted union over the $L^2$ prototype pairs of a unit pair collapses to $M_{ij}=\sum_{u\in\mathcal{U}_i}\sum_{v\in\mathcal{V}_j}\eta^V_{iu}\eta^T_{jv}\,m_{uv}=G^V_i+G^T_j-G^V_i\odot G^T_j$ with mixed gates $G^V_i=\sum_{u\in\mathcal{U}_i}\eta^V_{iu}g^V_u$ and $G^T_j=\sum_{v\in\mathcal{V}_j}\eta^T_{jv}g^T_v$, so a pair-specific support is cacheable per gallery unit.

\textbf{Density-normalized masked cosine.} A cosine on a small support inflates, so a learned selector would shrink its supports; we score a unit pair as
\begin{equation}
\cosm(x_i,y_j;M_{ij})=\frac{(x_i\odot M_{ij})^{\top}(y_j\odot M_{ij})}{\|x_i\odot M_{ij}\|_2\,\|y_j\odot M_{ij}\|_2+\epsilon}\cdot\frac{\|M_{ij}\|_1}{\rho d},
\label{eq:cosm}
\end{equation}
$\epsilon=10^{-6}$, whose last factor normalizes by the pair density: by Cauchy--Schwarz $|\cosm|\le\|M_{ij}\|_1/(\rho d)$, one at the target density, below one for sparser supports, and above one for denser ones. The penalty constrains the mean, so $9\%$ of test unit pairs exceed it, by at most $1.21$; on validation the factor averages $1.00$ on matched and $0.99$ on mismatched unit pairs, so denser gates confer no systematic advantage, and clipping it at one changes results within noise (Table~\ref{tab:abl}); acting on the pair support, it does not reward disjoint gates either. Unit scores enter bidirectional attention pooling to give $S_{\mathrm{loc}}$; a global term $S_{\mathrm{glob}}$ is the masked cosine of the pooled projections on the union of their routed prototypes' gates; the reranking score is $S=w_0S_0+w_1S_{\mathrm{loc}}+w_2S_{\mathrm{glob}}$ with $w=\mathrm{softmax}(\omega)$, learned as $(0.31,0.46,0.23)$, where $S_0$ is the first stage's product-quantized cosine, outside Proposition~\ref{prop:support} and removable within noise (Table~\ref{tab:abl}). On the camera benchmarks $S$ lies in about $[0.35,0.69]$. The \emph{dense form} ($M\equiv\ones$, same pooling, global term, and fusion) is the control isolating the supports.

\textbf{Cache.} Each gallery image stores, per unit, int8 values on the coordinates where its mixed gate $G^V_i$ exceeds $0.05$, 94 of 1024 on average (mostly the top prototype's 102), a 128-byte support bitmap, eight prototype ids, eight fp16 routing weights, and a scale: 248 bytes per unit, 8{,}184 bytes or 8.0\,KB per frame with the pooled projection. The threshold was chosen on seen validation data, the largest of $\{0.02,0.05,0.10,0.20\}$ that keeps validation mAP within $0.1$ of caching every nonzero coordinate of $G^V_i$ (test thermal mAP $24.7$, $24.6$, $24.2$, $23.1$ at $9.2$, $8.0$, $7.6$, $7.0$\,KB per frame). A fused kernel rescores each candidate from its cache, evaluating~\eqref{eq:cosm} on the cached coordinates of $x_i$ with the density factor of the full union, whose mass the cached bitmap and the query's gate determine; the deployed support is therefore narrower than the training-time union, and every threshold below is solved on the deployed form. On matched pairs the two gates share 20 of their 102 coordinates and the text-only coordinates carry $23\%$ of the score mass; dropping them costs $0.7$ thermal mAP against the exact union (33.8\,KB, Table~\ref{tab:abl}), the price of a $4.2\times$ smaller cache, and training on the deployed form recovers about half of it.

\subsection{Paired Interventions}
\label{sec:twins}
\textbf{Environment twins.} Physical twins are same-instant frames from synchronized cameras of different viewpoints or sensors: in MEVA~\cite{corona2021meva}, an activity visible in two overlapping training cameras for at least two seconds yields a pair; we use 11 camera pairs, two of them colour--thermal. Edited twins come from instruction-guided edits~\cite{brooks2023instructpix2pix} that render night, rain, fog, and snow, and from programmatic sensor noise, motion blur, and JPEG recompression, each at three severities: every image receives twelve editor renderings, 276{,}000 for the 13{,}000 training frames and 10{,}000 MS-COCO images, and nine programmatic corruptions computed on the fly. Vision--language models can report objects absent from the image~\cite{liu2026dualpathwaycircuitsobjecthallucination}, so we check object retention separately from the description score. A \emph{validity filter} admits a candidate only if the event survived it: a VQAScore judge on CLIP-FlanT5~\cite{lin2024vqascore}, unrelated to our backbone, must score the description at $0.9$ times its factual score or more, an open-vocabulary detector~\cite{liu2024groundingdino} must recover $90\%$ of the annotated objects at IoU $\ge0.5$, and the backbone's pooled cosine to the factual frame must lie in the loose band $[0.60,0.95]$. It admits $66\%$ of the editor renderings and $77\%$ of the programmatic ones, $71\%$ of the 21 candidates per image (about 8 and 7), $84\%$ at mild and $58\%$ at severe severity: the admitted set is biased toward edits the event survives, its purpose, and toward milder shifts, its cost, which the real-condition and thermal tests below check. \textbf{Event twins.} Descriptive twins edit one element of a description with a language model (actor, attribute, object, or relation), kept only if an entailment check marks them as contradicting the original, three per description; temporal twins are frames of the same camera within ten minutes that carry another annotated event.

\subsection{Objectives}
Let $\calC_{\mathrm{tr}}$ be the training candidate set of a description $t$, one positive frame $x$ and $C_{\mathrm{tr}}-1$ first-stage negatives, $\pi_{\tau_s}$ the softmax of $S/\tau_s$ over $\calC_{\mathrm{tr}}$, $\pi^E_{\tau_s}$ the same with the environment twin $x^E$ in place of $x$, and $\ell_{\mathrm{rank}}$ a hardest-in-batch margin loss on $S$. Twin consistency asks that the substitution leave the distribution over candidates and the support unchanged:
\begin{equation}
\ell_{\mathrm{cons}}=\mathrm{KL}\!\left(\pi_{\tau_s}\,\|\,\pi^E_{\tau_s}\right)+\beta\,\bigl\|\bar G^V(x)-\bar G^V(x^E)\bigr\|_1,
\label{eq:cons}
\end{equation}
where $\bar G^V$ is the mean mixed gate of a frame; the second term penalizes the change of support that a change of routing induces. Twin sensitivity separates event twins by a margin $\nu$, $\ell_{\mathrm{sens}}=[\nu-S(x,t)+S(x,t^Y)]_+ + [\nu-S(x,t)+S(x^Y,t)]_+$. The total loss is $\ell=\ell_{\mathrm{rank}}+\lambda_c\ell_{\mathrm{cons}}+\lambda_s\ell_{\mathrm{sens}}+\ell_{\mathrm{sup}}$ with $\lambda_c=0.5$, $\lambda_s=0.3$, $\beta=0.1$, $\nu=0.2$, $\tau_s=0.05$, chosen on validation. The weights stay fixed; the consistency KL and the do($E$) gate mass fall steadily and flatten over the last three epochs (Fig.~\ref{fig:results}e), so convergence does not hinge on early stopping, which only guards against overfitting.

\begin{proposition}[Idealized coordinate model]
\label{prop:support}
Let a unit pair be $x=z+n$ and $y$ with $\|y\|_2=1$, $|y_q|=O(d^{-1/2})$, a signal $z$ with $\|z\|_2=\Theta(\sqrt d)$, $|z_q|=O(1)$, and independent zero-mean unit-variance noise $n_q$ with a density. Let an environment intervention add $\zeta$ to $x$ on a coordinate set $\mathcal{Q}_E$, $|\mathcal{Q}_E|=k_E$, $|\zeta_q|=\delta_E$, and an event intervention add $\gamma$ to $z$ on $\mathcal{Q}_Y$, $|\mathcal{Q}_Y|=k_Y$, norm-preserving and \emph{sign-consistent}, $\gamma_q\,y_q<0$ on $\mathcal{Q}_Y$. Let $M$ be a support with $\|M\|_1=\rho d$ that the environment intervention leaves fixed, with the masked norms at their mean-field value $\|x\odot M\|_2^2=\rho\|x\|_2^2$. Then (i) the intervened dense cosine is exactly $\bigl(\cos+\zeta^{\top}y/(\|x\|\|y\|)\bigr)(1+\chi)^{-1/2}$, $\chi=(2z^{\top}\zeta+2n^{\top}\zeta+k_E\delta_E^2)/\|x\|^2$: the first-order terms are $\Theta(\sqrt{k_E}\,\delta_E/d)$ for shifts of random sign and $\Theta(k_E\delta_E/d)$ when the shift aligns with $y$ or $z$, and the norm term $\Theta(k_E\delta_E^2/d)$ is positive, shrinks every cosine towards zero, and dominates the random-sign terms once $\sqrt{k_E}\,\delta_E\gg1$; on any $M$ with $M\cap\mathcal{Q}_E=\emptyset$ all three vanish and $\cosm$ is unchanged. (ii) For a single pair, \eqref{eq:cons} is zero if $M\cap\mathcal{Q}_E=\emptyset$ and, almost surely in $n$, only then; the masked gap to the event twin is $-\sum_{q\in M\cap\mathcal{Q}_Y}\gamma_qy_q/(\rho\|x\|\|y\|)$ up to score noise and grows with $M\cap\mathcal{Q}_Y$ by sign consistency, so $\ell_{\mathrm{sens}}$ is non-increasing in it and zero only once the gap reaches $\nu$. If $\mathcal{Q}_E\cap\mathcal{Q}_Y=\emptyset$ and $k_Y\le\rho d\le d-k_E$, a support containing $\mathcal{Q}_Y$ and excluding $\mathcal{Q}_E$ minimizes both losses, uniquely so when no proper subset of $\mathcal{Q}_Y$ attains $\nu$ or under a strictly decreasing surrogate such as the softplus; when the sets overlap, the losses trade off on the overlap. (iii) On a support $M\supseteq\mathcal{Q}_Y$ the ratio of that gap to the noise of the masked inner product exceeds the dense cosine's by $\sqrt{d/|M|}$. (iv) If the intervention also moves the support to $M'$ with $\|M'\|_1=\rho d$, the masked cosine changes by a further $O(\|M-M'\|_1/(\rho d))$.
\end{proposition}
\begin{IEEEproof}[Sketch]
(i) follows from $\|x+\zeta\|^2=\|x\|^2+2x^{\top}\zeta+\|\zeta\|^2$: each cross term sums $k_E$ terms of size $\delta_E|y_q|$, $\delta_E|z_q|$, or $\delta_E|n_q|$, hence $\Theta(\sqrt{k_E}\delta_E)$ for random signs and $\Theta(k_E\delta_E)$ when aligned, against $\|x\|\|y\|=\Theta(\sqrt d)$ and $\|x\|^2=\Theta(d)$; a mask excluding $\mathcal{Q}_E$ removes all changed coordinates. (ii) The masked score sees $x$ only through $M\cap\mathcal{Q}_E$ and $M\cap\mathcal{Q}_Y$; on a fixed $M$ meeting $\mathcal{Q}_E$ the change of $\cosm$ is a non-constant analytic function of $n$, almost surely nonzero; at the mean-field norm the gap is a sum of positive terms over $M\cap\mathcal{Q}_Y$, the density bounds admitting both. (iii) The gap is common to both scorers; the inner-product noise is $\Theta(\sqrt{|M|/d})$ on $M$ and $\Theta(1)$ densely. (iv) The cosines differ only on $M\,\triangle\,M'$, each coordinate contributing $O(1/d)$ to a numerator of order $\rho$.
\end{IEEEproof}
The proposition concerns one unit pair under a fixed binary support, whereas the scorer pools soft, prototype-shared supports; it describes the per-coordinate mechanism each loss rewards and predicts no retrieval metric. Its two kinds of term bear differently on the two tasks. When $\zeta$ does not depend on the frame, the norm term in (i), at $\sqrt{k_E}\,\delta_E\approx20$ on our data an order of magnitude above the random-sign terms, is common to every frame of one environment: it moves scores, and with them a fixed threshold, but not the order within the environment. It thus explains why per-camera standardization recovers part of the control's false-alert rate (Section~\ref{sec:alerts}), while ranking under shift moves with the frame-dependent terms, whose share the calibration control of Section~\ref{sec:retrieval} measures. The premises hold only in part: on validation twins $\mathrm{do}(E)$ displaces $42\%$ of the coordinates by more than one noise standard deviation ($k_E\approx430$, $\delta_E\gtrsim1$), carrying $80\%$ of the displacement energy, so the system works in the overlap regime of (ii), the gates excluding most but not all of the shift; most twins keep their routing, and the gate term of~\eqref{eq:cons} bounds the rest through (iv).

\subsection{Interventional Margin Decision}
\label{sec:decision}
For a flagged frame $x$ and an alert description $a$ with descriptive twins $\{\tilde a_k\}_{k=1}^{K}$ ($K=3$), the \emph{margin} $\Delta(x,a)=S(x,a)-\max_k S(x,\tilde a_k)$ replaces the score as evidence. Formally $\Delta$ is a score contrast against hand-specified hard negative descriptions; it estimates the effect of the description-side intervention $\mathrm{do}(Y{:}\,a\to\tilde a_k)$ on a fixed frame only insofar as the twins enumerate the alternatives a scene-driven score would prefer (Section~\ref{sec:alerts} measures the rest). The decision is a constrained programme solved on validation data: choose $(\theta_\Delta,\kappa)$ to minimize the false-alert rate subject to recall $\ge0.90$, deferral $\le5\%$, and the per-frame latency budget; the verifier raises the alert when $\Delta\ge\theta_\Delta+\kappa$, defers when $|\Delta-\theta_\Delta|<\kappa$, and suppresses otherwise, a deferred frame being decided by the margin $\Delta'$ of the next keyframe, two seconds later, against $\theta_\Delta$. The solution is $\theta_\Delta=0.068$ and $\kappa=0.008$ for \method{}, the widest band under the deferral bound on validation.

\section{Experiments}
\label{sec:exp}
\begin{table*}[t]
\centering
\caption{Retrieval: 18 external systems, 13 controlled variants (mean over five seeds). CityFlow-NL: test MRR and R@5 (\%), identity-clean cross-camera MRR. MEVA-Act: seen, unseen, thermal mAP (\%). MS-COCO 5K: $\Rsum$, clean and under seven medium edits.}
\label{tab:main}
\scriptsize
\setlength{\tabcolsep}{11.25pt}
\renewcommand{\arraystretch}{0.64}
\begin{tabular}{lccc ccc cc}
\toprule
& \multicolumn{3}{c}{CityFlow-NL} & \multicolumn{3}{c}{MEVA-Act mAP} & \multicolumn{2}{c}{MS-COCO $\Rsum$}\\
\cmidrule(lr){2-4}\cmidrule(lr){5-7}\cmidrule(lr){8-9}
System & MRR & R@5 & cross-cam.\ MRR & seen & unseen & thermal & clean & intervened\\
\midrule
\multicolumn{9}{l}{\textit{Frozen first stages without reranking (deterministic; BLIP-2 and the backbone saw MS-COCO in training; CLIP's clean value is the published one)}}\\
CLIP ViT-L/14@336 (frozen) & 0.214 & 42.3 & 0.171 & 20.1 & 15.9 & 9.2 & 400.4 & 384.1\\
SigLIP SO400M (frozen) & 0.251 & 48.0 & 0.203 & 24.3 & 18.8 & 11.4 & 471.3 & 453.9\\
BLIP-2 ITC (frozen) & 0.273 & 51.2 & 0.221 & 27.0 & 20.6 & 12.5 & 503.6 & 486.0\\
Frozen backbone ($S_0$) & 0.312 & 56.1 & 0.254 & 31.2 & 24.1 & 14.8 & 521.2 & 505.8\\
\midrule
\multicolumn{9}{l}{\textit{External rerankers of the $S_0$ shortlist at the matched budget (within 5\% of 7.9M parameters; same units, negatives, loss family, and tuning)}}\\
MLP head on pooled features & 0.331 & 57.9 & 0.254 & 32.4 & 24.9 & 15.0 & 522.6 & 506.6\\
Late interaction (MaxSim) & 0.343 & 59.0 & 0.263 & 33.1 & 25.3 & 15.4 & 523.8 & 507.6\\
Late interaction, 2-bit residual (PLAID-style) & 0.341 & 58.7 & 0.261 & 32.9 & 25.0 & 15.2 & 523.5 & 507.2\\
NAAF (retrained) & 0.346 & 59.4 & 0.267 & 33.5 & 25.6 & 15.5 & 524.0 & 507.9\\
DIAS (retrained) & 0.349 & 59.8 & 0.269 & 33.7 & 25.8 & 15.6 & 524.3 & 508.1\\
\rowcolor{ctrltint} Cross-attn + lift (prespecified control) & 0.358 & 61.2 & 0.273 & 34.5 & 26.3 & 16.0 & 524.5 & 508.6\\
Cross-attn + lift + unpaired aug. & 0.360 & 61.5 & 0.280 & 34.7 & 27.0 & 17.1 & 524.4 & 510.3\\
Cross-attn + lift + IRM & 0.357 & 61.0 & 0.282 & 34.3 & 27.2 & 17.4 & 524.1 & 510.8\\
Cross-attn + lift + DANN & 0.355 & 60.8 & 0.279 & 34.1 & 26.9 & 17.0 & 523.9 & 510.0\\
Cross-attn + lift + CAD & 0.362 & 61.8 & 0.285 & 35.0 & 27.6 & 17.9 & 524.6 & 511.4\\
Cross-attn + lift + IRM (cameras as envs) & 0.358 & 61.1 & 0.283 & 34.4 & 27.5 & 17.6 & 524.0 & 509.9\\
Cross-attn + lift + DANN (cameras as envs) & 0.356 & 60.9 & 0.281 & 34.2 & 27.7 & 18.1 & 523.8 & 509.7\\
\midrule
\multicolumn{9}{l}{\textit{Controlled variants of ours at the same budget (LoRA-tuned backbone; control and dense form of our scorer with and without twins; sparse scorer)}}\\
Backbone, LoRA-tuned with twins & 0.352 & 60.4 & 0.275 & 34.0 & 27.5 & 18.8 & 523.8 & 514.2\\
Cross-attn + lift + CAD + physical twins & 0.364 & 62.0 & 0.288 & 35.2 & 27.9 & 18.6 & 524.7 & 511.6\\
Cross-attn + lift + twin losses & 0.371 & 62.8 & 0.304 & 35.6 & 29.3 & 20.4 & 524.9 & 515.0\\
Dense unit cosine ($M{\equiv}\mathbf{1}$), no twins & 0.371 & 62.9 & 0.283 & 36.0 & 26.9 & 16.3 & 525.8 & 509.8\\
Dense unit cosine + twins as augmentation & 0.375 & 63.6 & 0.293 & 36.4 & 28.5 & 18.2 & 525.9 & 511.9\\
Dense unit cosine + env.-subspace projection & 0.374 & 63.4 & 0.295 & 36.2 & 28.9 & 19.4 & 525.7 & 512.6\\
Dense unit cosine + twin losses & 0.396 & 65.3 & 0.322 & 37.6 & 30.5 & 21.7 & 526.0 & 516.0\\
Sparse supports, no twins & 0.381 & 64.0 & 0.289 & 36.8 & 27.6 & 16.9 & 526.7 & 510.9\\
Sparse supports + IRM & 0.384 & 64.3 & 0.296 & 36.9 & 28.3 & 18.0 & 526.4 & 512.7\\
+ twins as augmentation & 0.386 & 64.6 & 0.301 & 37.4 & 29.0 & 19.2 & 526.5 & 513.4\\
\rowcolor{ourblue} \textbf{\method{} (full)} & \textbf{0.414} & \textbf{68.1} & \textbf{0.344} & \textbf{40.3} & \textbf{33.4} & \textbf{24.6} & \textbf{526.9} & \textbf{518.8}\\
\midrule
\multicolumn{9}{l}{\textit{Cross-encoder references outside the budget (Qwen2-VL-2B read as a cross-encoder; cascades reorder the top-16 of their input ranking)}}\\
Cross-encoder, zero-shot (all 256) & 0.372 & 62.9 & 0.302 & 36.0 & 28.4 & 18.1 & 522.9 & 511.0\\
Cross-encoder, LoRA (all 256) & 0.448 & 71.2 & 0.364 & 42.6 & 35.1 & 25.9 & 527.4 & 519.9\\
$S_0$ top-16 $\to$ cross-enc. & 0.431 & 69.0 & 0.349 & 41.4 & 33.0 & 23.7 & 526.0 & 516.9\\
\method{} top-16 $\to$ cross-enc. & 0.446 & 70.6 & 0.368 & 42.3 & 35.4 & 26.4 & 527.2 & 520.5\\
\bottomrule
\end{tabular}

\end{table*}

\subsection{Setup}
\label{sec:setup}
\textbf{Benchmarks.} \emph{CityFlow-NL}~\cite{feng2021cityflownl} has 2{,}498 vehicle tracks from 40 cameras at 10 intersections with three descriptions each; its test labels are unpublished, so we split 1{,}812/343/343 tracks into train, validation, and test, stratified by intersection and vehicle identity, score a track by the mean $S$ of four frames, and report MRR and R@5. A \emph{cross-camera} split tests on all 371 tracks of intersections I07 and I09 and trains and validates on 1{,}516 tracks of the other eight, excluding the 319 whose vehicles also appear at I07 or I09 and the 292 stratified test tracks there, so Fig.~\ref{fig:results}d compares seen and held-out intersections on tracks that neither the cross-camera nor the standard-split model has trained on. \emph{MEVA-Act} is our activity-retrieval protocol on MEVA~\cite{corona2021meva}: 37 activity types as 111 queries over 12{,}480 annotated instances, each represented by its center frame. The 8{,}560 instances of the 18 \emph{seen} cameras (of 28) split by recording session into 5{,}752 training, 848 validation, and 1{,}720 test instances, test sessions disjoint in time from training, after dropping 240 training-session instances that co-occur with one on a held-out camera. The 6 unseen colour and 4 thermal cameras appear in no training frame or twin pair but share the facility and actors with the seen ones: a viewpoint and sensor shift, not a new site. mAP is computed over each split's full test gallery of annotated center frames, whose top 256 under the first stage hold $79\%$, $72\%$, and $61\%$ of a query's positives. \emph{MEVA-Alert} uses 9 alert-relevant activities (Fig.~\ref{fig:alerts}c). Alerts reach a verifier through a trigger, here the cascade's own first stage: each keyframe is scored against the alert descriptions and flagged above a threshold set for $98\%$ recall on seen validation. This trigger is itself environment-sensitive: it flags 38 frames per camera-hour on both splits, one alert per 4.3 non-alert frames on seen and per 4.5 on shifted cameras, where it recovers $96\%$ of alert instances. By sensor, $98\%$ on unseen colour and $93\%$ on thermal cameras: the sensor change lowers $S_0$ by about $0.02$ on alert and non-alert frames alike, the norm term of Proposition~\ref{prop:support}(i), so a colour-calibrated cutoff admits fewer thermal frames; per-camera standardization of $S_0$ on unlabelled keyframes restores $97\%$ at $40$ flags per camera-hour. All numbers below keep the static cutoff. Instance-level rates count instances with at least one sampled keyframe ($96\%$ of all at $0.5$\,fps, Section~\ref{sec:edge}), so over the continuous video this trigger recovers about $92\%$. The false-alert rate (FAR) is the raised share of flagged non-alert frames and recall is measured among flagged alert frames, so rates are compared across systems within a split and across splits as false alerts per camera-hour; R90 is $88\%$ of such instances on seen and $86\%$ on shifted cameras, $84\%$ on the thermal cameras alone. \emph{MS-COCO 5K}~\cite{lin2014coco} is a sanity check for general retrieval ($\Rsum$) and the testbed for the seven edited conditions (test edits pass the same filter). \emph{ACDC}~\cite{sakaridis2021acdc} is an editor-free test on real fog, night, rain, and snow driving scenes with normal-condition references of the same scenes: the 2{,}006 adverse scenes with public panoptic annotation and their references, 4{,}012 images. Each query is templated from its scene's annotation (objects, counts, lanes, never the condition), every adverse image whose annotation satisfies it is relevant (1.4 on average), and a reference is a same-scene distractor where its annotation or the filter's detector shows the query unmet ($91\%$ of scenes); this is scene-content, not activity, retrieval. \emph{VIRAT Ground 2.0}~\cite{oh2011virat} is the cross-site test: 11 outdoor scenes at other facilities, with other actors and cameras, released in 2011 against MEVA's 2018 collection and sharing its programme and activity vocabulary, so the shift is of site, actors, sensors, and years, not task. Its 9 activity types shared with MEVA-Act (3{,}480 center frames) are queried with MEVA-Act paraphrases over the gallery and its 5 shared alert types verified at the MEVA-validation thresholds; no VIRAT frame enters training.

\textbf{Systems compared.} Table~\ref{tab:main} compares 18 external systems, none using our twins or supports, and 13 controlled variants of ours in four groups: frozen first stages (CLIP ViT-L/14 at 336\,px~\cite{radford2021clip}, SigLIP SO400M~\cite{zhai2023siglip}, BLIP-2 ITC~\cite{li2023blip2}, and the VLM2Vec-V2 backbone on Qwen2-VL-2B~\cite{meng2025vlm2vecv2}); external rerankers at the matched budget of $7.9\mathrm{M}\pm5\%$ parameters (an MLP head, MaxSim~\cite{khattab2020colbert} with fp16 and 2-bit residual caches~\cite{santhanam2022plaid}, NAAF~\cite{zhang2022naaf} and DIAS~\cite{ma2024dias} retrained to their published MS-COCO results, the cross-attention control, prespecified before any twin model was trained and hence external, and six published invariance variants of it); our variants, among them the dense form with twins as augmentation and with the subspace spanned by twin differences $x-x^E$ removed in closed form (LEACE-style~\cite{belrose2023leace}, rank 64); and the backbone as a cross-encoder~\cite{lin2024vqascore}, zero-shot and LoRA-tuned, with cascades over the top-16 of the first stage or of \method{}. Every system had twenty validation configurations (14 GPU-hours per seed on one A100). Every gain called a gain below has a 95\% paired bootstrap interval (10{,}000 resamples) excluding zero over the test's independent units (activity types for MEVA, held-out tracks for CityFlow-NL, images for cytology, never a query's paraphrases); we quote intervals for the headline gains and say ``within noise'' where they cover zero. \textbf{Implementation and budget.} Training uses AdamW (peak learning rate $2\times10^{-4}$), batches of 256 descriptions with $C_{\mathrm{tr}}=64$ candidates, and 12 epochs with early stopping; each frame carries two environment twins per epoch (physical where one exists), three descriptive twins, and one temporal twin. The edge budget is $100$\,ms p50 and $1$\,J per query on a 16\,GB Jetson Orin NX, cache on local NVMe; text encoding ($41$\,ms) counts in end-to-end latency (Section~\ref{sec:edge}), not reranking time, and cross-encoders lie outside it.

\subsection{Retrieval Across Camera Networks}
\label{sec:retrieval}
The frozen VLM2Vec-V2 backbone, the strongest first stage, supplies every reranker's shortlist. On CityFlow-NL \method{} reaches an MRR of $0.414$ against $0.358$ for the control, and $0.344$ against $0.273$ on the cross-camera split (gain $0.049$ to $0.093$, largest on the held-out intersections, Fig.~\ref{fig:results}d). On MEVA-Act it gains $5.8$ mAP over the control on seen test sessions, $7.1$ on unseen cameras ($5.0$ to $9.2$ over activity types), and $8.6$ on thermal cameras ($6.6$ to $10.6$). Without colour, two parts of training keep the score off the background: temporal event twins share their camera's background but not its event, so the sensitivity loss penalizes background-driven scores, and colour--thermal physical twins require equal scores across the sensor change. It leads the strongest external system within the edge budget in each column by $0.052$ MRR, $5.7$ unseen, $6.5$ thermal, and $7.4$ intervened $\Rsum$. The cascade over its top-16 matches or exceeds the full LoRA cross-encoder on every shifted column.

\textbf{What each part contributes.} Table~\ref{tab:main} separates the ingredients along a ladder. Sparse supports without twins gain over the control on every column, but less under shift, from $2.3$ mAP on seen to $0.9$ on thermal cameras, and drop $19.9$ mAP from seen to thermal against the control's $18.5$: a sparser comparison is not by itself more invariant. The twin losses supply the invariance: $4.4$ thermal mAP on the cross-attention control ($2.9$ to $5.9$), $5.4$ on the dense form of our scorer, $7.7$ on the sparse scorer. The last step isolates the supports within one architecture, and both forms decompose alike, augmentation first and the losses on top ($1.9$ and $3.5$ dense, $2.3$ and $5.4$ sparse): confined to the gated coordinates, the twins gain $2.3$ mAP more, about forty percent ($0.4$ to $4.2$ over activity types). Proposition~\ref{prop:support}(iii) points this way but predicts no ratio of mAP gains, and the ladder's first step changes several things at once. Three controls qualify the gain. Projecting out, in closed form, the environment subspace that the twin differences span gains the dense scorer $3.1$ thermal mAP ($1.9$ to $4.3$), more than any invariance baseline and less than the twin losses; in front of \method{} it changes nothing, and retraining \method{} in a randomly rotated basis loses $3.6$ (Table~\ref{tab:abl}), so the supports exploit a structure of the fitted basis that a linear subspace captures only in part. A per-camera affine calibration of the final score, fitted on unlabelled gallery scores, raises the control's thermal mAP by $0.6$ and \method{}'s by $0.2$ and leaves $8.2$ of the $8.6$ gain, so the retrieval gain is not a per-environment scale effect. Invariance imposed on the dense control by other means (augmentation, IRM, DANN, CAD, with conditions or cameras as environments) gains at most $2.1$ thermal mAP, $2.6$ for CAD given our physical twins. On MS-COCO the margin over the control is small on clean images and $10.2$ $\Rsum$ under edited conditions (Fig.~\ref{fig:results}a), $8.0$ on the $29\%$ of edits the filter rejects.

\textbf{Another site, real conditions, scale, and frames.} On VIRAT every system falls, the first stage to $11.8$ mAP, but the order holds: $13.6$ for the control, $19.3$ for \method{}, $20.1$ for the LoRA cross-encoder; the interval over the nine shared types ($3.5$ to $7.9$) is wide, and \method{} leads the control in each of the eleven scenes. The first-stage trigger recovers $94\%$ of VIRAT's alert instances at $33$ flags per camera-hour, and at the MEVA-validation thresholds \method{} with margin and deferral verifies the five shared alert types at $86.4\%$ recall and $17.1\%$ FAR against $80.9\%$ and $26.8\%$ for the control, deferring $5.6\%$, so a new site needs the weekly re-solution as new cameras do. On ACDC, which no editor touched, \method{} retrieves the described scene at R@5 of $50.8$ against $43.1$ for the control and $37.9$ for the first stage ($5.2$ to $10.2$ over scenes), $40.6$ against $30.9$ at night, and ranks the positive above its same-scene reference, a real event twin, for $71\%$ of queries against $58\%$. A deployed gallery holds every keyframe: adding up to a million unannotated keyframes of the unseen cameras (drawn from annotated intervals, hence negatives for every query; Fig.~\ref{fig:results}c) lowers the share of positives in $S_0$'s top 256 from $72\%$ to $33\%$, \method{}'s mAP from $33.4$ to $21.7$, and the control's from $26.3$ to $15.2$. As in remote sensing, preserving detail in an image and recovering it through a frozen encoder are distinct requirements~\cite{dong2026lance,dong2026closeloopretrievabilitygap}. Both rerankers are bounded by first-stage recall, which the twins leave untouched; at about fifteen points per decade of gallery size, the share falls near $11\%$ at the $3\times10^{7}$ keyframes a node retains over ninety days. Three things move it: a wider shortlist, $C=1{,}024$, restores $49\%$ and $26.1$ mAP at $146$\,ms, inside the budget only in batches; the twin-tuned LoRA backbone of Table~\ref{tab:main} as first stage restores $40\%$ and $24.3$; and operator queries carry a time window, a day over one node's cameras being $3.5\times10^{5}$ frames. As many MEVA activities are temporal, a three-frame variant encodes start, center, and end frames jointly into the 32 units, gaining $1.6$, $2.2$, and $2.8$ mAP on seen, unseen, and thermal cameras ($1.1$, $1.3$, and $1.5$ for the control given the same frames) and lifting the direction-paired alert types' recall to $91$--$93\%$, at three times the encoding cost.

\begin{table}[t]
\centering
\caption{Alert verification on MEVA-Alert (mean over five seeds). Left: FAR (\%) at $90\%$ recall among flagged alert frames, threshold swept per split, on seen and shifted (unseen, thermal) cameras, and mean FAR over recall $80$--$95\%$ on shifted cameras. Right: shifted-camera recall and FAR at validation-fixed thresholds. z-norm rows standardize scores per camera on unlabelled flagged frames.}
\label{tab:alert}
\scriptsize
\setlength{\tabcolsep}{2.05pt}
\renewcommand{\arraystretch}{0.64}
\begin{tabular}{lccccc}
\toprule
& \multicolumn{2}{c}{FAR at R90 (\%)} & \multicolumn{1}{c}{$\overline{\mathrm{FAR}}_{80\text{--}95}$} & \multicolumn{2}{c}{validation $\theta$, shifted}\\
\cmidrule(lr){2-3}\cmidrule(lr){4-4}\cmidrule(lr){5-6}
Evidence for the decision & seen & shifted & shifted & recall (\%) & FAR (\%)\\
\midrule
Frozen backbone ($S_0$) & 27.4 & 41.2 & 43.7 & 80.1 & 33.6\\
MLP head & 25.9 & 39.5 & 41.9 & 80.8 & 32.4\\
Late interaction (MaxSim) & 24.6 & 38.1 & 40.4 & 81.5 & 31.2\\
DIAS & 23.8 & 37.4 & 39.6 & 81.9 & 30.6\\
Control (cross-attn + lift) & 23.1 & 36.8 & 39.0 & 82.4 & 30.0\\
Control, per-camera z-norm & 22.8 & 31.4 & 33.3 & 83.3 & 26.1\\
Control + CAD & 21.9 & 33.9 & 35.9 & 83.0 & 27.9\\
Control + margin & 18.7 & 29.6 & 31.7 & 83.6 & 24.0\\
Control + margin + deferral & 16.2 & 25.9 & 27.6 & 84.0 & 22.3\\
\midrule
Sparse supports, no twins & 19.6 & 33.0 & 33.8 & 83.9 & 27.1\\
\rowcolor{ourblue} \method{} (score) & 15.8 & 24.7 & 26.2 & 85.3 & 20.6\\
\method{}, per-camera z-norm & 15.6 & 22.0 & 23.3 & 85.9 & 18.3\\
\rowcolor{ourblue} \method{} + margin & 11.3 & 17.9 & 19.1 & 88.7 & 14.9\\
\rowcolor{ourblue} \textbf{\method{} + margin + deferral} & \textbf{9.6} & \textbf{15.3} & \textbf{16.3} & \textbf{89.1} & \textbf{13.5}\\
\method{} + margin, two frames & 7.2 & 11.4 & 12.2 & 90.1 & 11.6\\
\midrule
Cross-enc.\ (0.18 s) & 13.6 & 22.1 & 23.4 & 85.9 & 18.4\\
Cross-enc.\ + margin (0.72 s) & 10.4 & 16.5 & 17.7 & 87.5 & 13.9\\
Cross-enc.\ + margin + deferral & 8.6 & 13.4 & 14.3 & 88.0 & 11.5\\
\bottomrule
\end{tabular}

\end{table}

\begin{table}[t]
\centering
\caption{Cost per query at $C{=}256$: p50 over three runs of 1{,}000 queries on a Jetson Orin NX 16\,GB (TensorRT fp16, int8 cache on NVMe, batch 1) and on an A100 with the cache in GPU memory; board energy above the 6.1\,W idle draw; cache per frame; frame encoding (184\,ms) excluded. Lower block: verification of one encoded frame.}
\label{tab:edge}
\scriptsize
\setlength{\tabcolsep}{3.8pt}
\renewcommand{\arraystretch}{0.64}
\begin{tabular}{lccccc}
\toprule
Reranker ($C{=}256$) & Orin ms & A100 ms & J/query & KB/frame & QPS\\
\midrule
MLP head (pooled) & 14 & 2.3 & 0.16 & 2.0 & 71\\
MaxSim (fp16 units) & 52 & 7.3 & 0.60 & 64.0 & 19\\
MaxSim, 2-bit residual & 49 & 7.0 & 0.57 & 8.4 & 20\\
NAAF (retrained) & 55 & 7.7 & 0.63 & 64.0 & 18\\
DIAS (retrained) & 48 & 6.6 & 0.55 & 16.5 & 21\\
Control (cross-attn + lift) & 61 & 8.6 & 0.70 & 18.6 & 16\\
\method{}, exact union & 64 & 8.9 & 0.74 & 33.8 & 16\\
\rowcolor{ourblue} \textbf{\method{}, sparse kernel} & \textbf{46} & \textbf{6.4} & \textbf{0.52} & \textbf{8.0} & \textbf{22}\\
\midrule
\method{}, top-$L{=}16$ & 49 & 6.8 & 0.55 & 9.5 & 20\\
\method{}, density $0.30$ & 51 & 7.1 & 0.58 & 10.1 & 20\\
\method{}, $A{=}B{=}256$ & 47 & 6.5 & 0.53 & 8.1 & 21\\
\method{}, fp16 unit cache & 47 & 6.5 & 0.53 & 11.0 & 21\\
\midrule
$S_0$ top-16 $\to$ cross-enc. & 2{,}900 & 108 & 31.0 & 900 & 0.3\\
\method{} top-16 $\to$ cross-enc. & 2{,}946 & 114 & 31.5 & 908 & 0.3\\
Cross-enc.\ (all 256) & 46{,}200 & 1{,}710 & 490 & 900 & 0.02\\
\midrule
\multicolumn{6}{l}{\textit{Alert verification per encoded frame (QPS = frames per second)}}\\
\method{} score (1 pair) & 1.1 & 0.21 & 0.012 & 8.0 & 909\\
\rowcolor{ourblue} \method{} + margin (4 pairs) & 2.3 & 0.33 & 0.026 & 8.0 & 435\\
\rowcolor{ourblue} \method{} + margin, 2 frames & 4.6 & 0.66 & 0.052 & 8.0 & 217\\
Cross-enc.\ score (1 pair) & 181 & 6.7 & 1.90 & 900 & 6\\
Cross-enc.\ + margin (4 pairs) & 724 & 26.7 & 7.70 & 900 & 1\\
\bottomrule
\end{tabular}

\end{table}

\subsection{Alert Verification}
\label{sec:alerts}
On MEVA-Alert (Table~\ref{tab:alert}), \method{}'s score raises fewer false alerts than the twin-free reranker's, and the margin (Section~\ref{sec:decision}) lowers the rate to $11.3\%$ on seen and $17.9\%$ on shifted cameras at R90 (Fig.~\ref{fig:alerts}a, c). There, most alert margins lie near $0.18$; a second mode near $0.04$ holds the twelve percent of alerts whose direction a single frame does not show (the four direction-paired types, recall $84$--$87\%$ against $92$--$95\%$ at the common threshold); and flagged non-alert frames sit near zero with a heavy tail of look-alike activities (Fig.~\ref{fig:alerts}d), the open-set case: frames carrying one of the 28 annotated non-alert activities, which no twin names, are raised at $21.6\%$ against $15.4\%$ for background.

A single keyframe's margin is a noisy measurement: within an alert instance, the margins of two keyframes two seconds apart correlate at only $0.2$. Resource-aware robot policies allocate extra reasoning to selected decisions~\cite{liu2026should}. Here deferral buys a second observation only for ambiguous alerts: with $\kappa$ held at its validation value and $\theta_\Delta$ swept, it lowers the shifted rate from $17.9$ to $15.3\%$ while deferring six percent of flagged frames; scoring every flagged frame by the mean margin of two keyframes reaches $11.4\%$ at twice the cost and a two-second delay on every alert, the better rule where that delay is acceptable (Fig.~\ref{fig:alerts}b). The margin helps every scorer (Table~\ref{tab:alert}); with deferral the cross-encoder ends $1.9$ points below \method{} at three hundred times the per-frame cost. Per-camera standardization on unlabelled flagged frames, the recalibration a deployment would try first, lowers the control to $31.4\%$ and \method{} to $22.0\%$, less than the margin.

At thresholds fixed on validation rather than swept to R90, the deployable operating point, \method{} with margin and deferral reaches $89.1\%$ recall at $13.5\%$ FAR on shifted cameras, the control $84.0\%$ at $22.3\%$, and the cross-encoder $88.0\%$ at $11.5\%$ (Table~\ref{tab:alert}, right). The deferral bound, imposed where the programme is solved, is exceeded under shift ($5.3\%$ of flagged frames against $4.4\%$ on seen cameras); since the deferral rate needs no labels the exceedance is visible at once, and the weekly re-solution, run over the six shifted test sessions in order on a five percent sample of the previous week's dispositions, removes it ($89.7\%$ recall, $12.9\%$ FAR, $4.8\%$ deferral; control $84.9\%$ and $21.5\%$), closing none of the gap. Counted per event (an instance is recalled if any of its flagged frames is raised; raised non-alert frames on one camera within ten seconds merge), \method{} recalls $93\%$ of instances at $2.6$ false events per camera-hour, the control $87\%$ at $4.3$. The trigger changes the population more than the verdict: a detector-based trigger (open-vocabulary detections with proximity and line-crossing rules) flags $29$ frames per camera-hour at one alert per $6.1$ and recovers $91\%$ of instances, and at the unchanged thresholds \method{} reaches $88.4\%$ recall at $15.8\%$ FAR on it, the control $83.1\%$ at $25.1\%$. At the first-stage trigger's flagged ratio, the deployable operating point gives $59\%$ precision, about $168$ false and $246$ true alerts per hour across forty cameras, a triage stage, not a replacement for review; at a one-in-twenty prevalence it would give $25\%$, so FAR bounds deployability.

\begin{table}[t]
\centering
\caption{Ablations and sweeps (mean over five seeds): MEVA-Act mAP (\%) on unseen and thermal cameras, cross-camera MRR, and MEVA-Alert FAR (\%) at R90 on shifted cameras with the margin. Row~1 matches Tables~\ref{tab:main} and~\ref{tab:alert}; sweep defaults $A{=}B{=}128$, $L{=}8$, density $0.18$, $K{=}3$ (others in the text).}
\label{tab:abl}
\scriptsize
\setlength{\tabcolsep}{4.6pt}
\renewcommand{\arraystretch}{0.64}
\begin{tabular}{lcccc}
\toprule
Variant & unseen & thermal & cross-cam.\ MRR & FAR\\
\midrule
\rowcolor{ourblue} \textbf{\method{} (full)} & \textbf{33.4} & \textbf{24.6} & \textbf{0.344} & \textbf{17.9}\\
\midrule
$-$ twin consistency loss & 30.1 & 20.3 & 0.310 & 22.6\\
$-$ twin sensitivity loss & 30.2 & 20.8 & 0.313 & 21.0\\
$-$ both twin losses (aug.) & 29.0 & 19.2 & 0.301 & 25.0\\
$-$ validity filter (all edits) & 31.9 & 22.1 & 0.331 & 19.8\\
$-$ physical twins (edited only) & 32.0 & 21.7 & 0.333 & 19.3\\
$-$ edited twins (physical only) & 31.2 & 23.5 & 0.321 & 19.5\\
$-$ temporal event twins & 32.6 & 23.8 & 0.337 & 18.9\\
$-$ descriptive event twins & 32.1 & 23.3 & 0.332 & 20.4\\
\midrule
Shuffled twin pairs & 28.3 & 18.0 & 0.293 & 28.4\\
$-$ density cap & 27.9 & 17.1 & 0.288 & 27.1\\
Strict cap $\min(1,\cdot)$ & 33.2 & 24.4 & 0.343 & 18.1\\
One gate per modality (CSN-style) & 29.0 & 18.8 & 0.297 & 25.2\\
Random prototype assignment & 29.4 & 19.3 & 0.300 & 24.6\\
Exact union (full $x_i$, 33.8 KB) & 34.1 & 25.3 & 0.350 & 17.4\\
Text-gate support only & 31.9 & 22.8 & 0.334 & 19.1\\
Intersection of the two gates & 30.8 & 21.9 & 0.327 & 19.9\\
Trained on the deployed support & 33.6 & 25.0 & 0.346 & 17.7\\
$-$ $S_0$ in the fusion ($w_0{=}0$) & 33.0 & 24.9 & 0.339 & 17.6\\
Free gate logits (no head $f$) & 33.1 & 24.3 & 0.342 & 18.2\\
Rotated basis (random orthogonal) & 30.1 & 21.0 & 0.318 & 21.4\\
+ env.-subspace projection & 33.6 & 24.8 & 0.345 & 17.8\\
fp16 unit cache & 33.5 & 24.6 & 0.344 & 17.9\\
Random supports (same density) & 24.6 & 15.1 & 0.250 & 39.0\\
\midrule
Density target $0.10$ & 31.8 & 22.7 & 0.329 & 20.1\\
Density target $0.30$ & 32.4 & 23.5 & 0.335 & 19.0\\
Margin with $K{=}1$ twin & 33.4 & 24.6 & 0.344 & 20.2\\
\bottomrule
\end{tabular}

\end{table}

\subsection{Edge Cost and Deployment}
\label{sec:edge}
\begin{figure*}[t]
\centering
\includegraphics[width=0.88\textwidth]{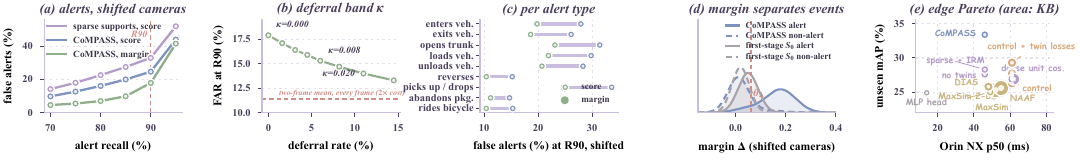}
\caption{Alerts and edge cost. (a) FAR vs.\ recall on shifted cameras. (b) FAR at R90 vs.\ deferral rate as $\kappa$ widens (two-frame rule shown). (c) FAR per alert type. (d) Margins on shifted cameras under \method{} and $S_0$. (e) Orin NX latency vs.\ unseen mAP (bubble: cache per frame).}
\label{fig:alerts}
\end{figure*}

In real-time road segmentation, network scaling~\cite{liu2023scalable} and task-specific adaptation~\cite{liu2024tsla} control the cost of processing each frame. Our budget separates that one-time cost from the cost of reading and scoring cached frames for each query. \method{} reranks 256 candidates in $46$\,ms from $8.0$\,KB per frame at $0.52$\,J (Table~\ref{tab:edge}; Fig.~\ref{fig:alerts}e), against $61$\,ms, $18.6$\,KB, and $0.70$\,J for the control; MaxSim, compressed from a $64$\,KB fp16 cache to $8.4$\,KB with 2-bit residuals~\cite{santhanam2022plaid}, stays $8.4$ unseen mAP below \method{} at equal cache. Latency splits into $11$\,ms of NVMe cache fetch, $29$\,ms of sparse kernel, and $6$\,ms of pooling and fusion ($93$\,ms end to end, with text encoding and first-stage search, on an idle node); eight concurrent queries share one batch (union fetch, one kernel launch) in $195$\,ms ($41$ queries/s). Under full ingest (eight cameras encoding, alerts verified) a query takes $112$\,ms at p50 and $211$ at p99, above the budget; stream priority for query kernels over encoding brings it to $97$ and $189$\,ms, the backlog clearing within the two-second keyframe interval. A density target of $0.30$ (Table~\ref{tab:edge}) keeps 160 coordinates per unit and costs $10.1$\,KB per frame and $51$\,ms and $0.58$\,J per query, $26\%$, $11\%$, and $12\%$ more, for $1.1$ thermal mAP less (Table~\ref{tab:abl}); a node's cache grows to $0.66$\,TB and the loaded p50 with priority to $102$\,ms, past the budget.

\textbf{Network, storage, capacity, and onboarding.} A camera uploads $0.6$\,Mb/s of JPEG keyframes to its node instead of a $4$\,Mb/s video stream to a cloud, $24$ against $160$\,Mb/s for forty cameras, and only shortlist identifiers and scores cross between nodes. Forty cameras at $0.5$\,fps, a rate at which $96\%$ of MEVA alert instances contain a keyframe, produce $14.3$\,GB of cache and codes a day; a node keeps its cameras' 90-day share and a replica of one peer's ($0.52$\,TB), the keyframes themselves in full for $14$ days ($0.73$\,TB) and as $12$\,KB thumbnails for the 90 days ($0.75$\,TB with the replica): $2.0$\,TB on one $4$\,TB drive. Frame encoding at $184$\,ms bounds a node to $5.4$ frames per second, so eight cameras take $74\%$ of the GPU and forty cameras need five nodes, each holding its shard and answering a query by scatter--gather. On a two-node prototype with sixteen recorded camera streams fed through the live ingestion path at their native rate over 1\,GbE, exchange and merge add $9$\,ms, nearly all of it independent of the shortlist size, as the identifiers and scores exchanged amount to a few kilobytes at $C=256$; a killed node's streams re-attach to its peer from the replica at $0.25$\,fps within $3.2$\,s; the five-node figures are the same layout scaled, not measured. A new site needs the frozen model, its keyframe streams, and a validation set for the programme; overlapping cameras help but are not required (VIRAT received the model unchanged); the edits are a one-time cost per training site; and $(\theta_\Delta,\kappa)$ are re-solved weekly on about $3{,}500$ operator dispositions plus a one percent sample of suppressed frames.

\begin{figure*}[t]
\centering
\includegraphics[width=0.88\textwidth]{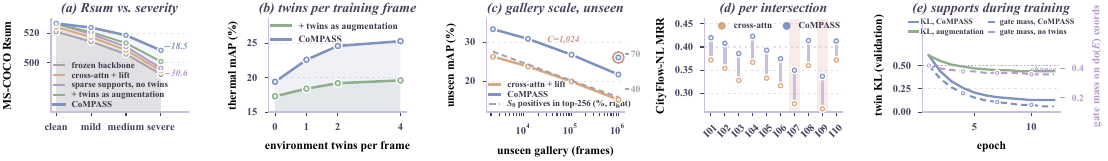}
\caption{Retrieval and training. (a) MS-COCO $\Rsum$ vs.\ severity. (b) Thermal mAP vs.\ twins per frame. (c) Unseen mAP and $S_0$ top-256 positive share vs.\ gallery size (ring: $C=1{,}024$). (d) Cross-camera MRR per intersection (shaded: held out). (e) Consistency KL, do($E$) gate mass (chance $42\%$).}
\label{fig:results}
\end{figure*}

\subsection{Ablations}
Table~\ref{tab:abl} removes one element at a time. The twin losses are nearly symmetric: without the consistency loss \method{} loses $3.3$ mAP on unseen and $4.3$ on thermal cameras and FAR rises from $17.9\%$ to $22.6\%$; without the sensitivity loss, $3.2$, $3.8$, and $21.0\%$; without both, $4.4$ and $5.4$. The gates explain the symmetry (Fig.~\ref{fig:results}e): the full model places $0.14$ of its gate mass on do($E$) coordinates (chance $0.42$) and $0.58$ on do($Y$) coordinates (chance $0.27$); consistency alone reaches $0.16$ and $0.44$, sensitivity alone $0.29$ and $0.57$, so each loss alone leaves environment coordinates or weak event coordinates in the support. Keeping every edit without the validity filter costs $2.5$ thermal mAP; shuffled pairs fall below the augmentation row, consistent with the damage that mismatched training pairs do to deep models~\cite{zhao2025poisoning}; random supports of matched density fall below the control, and without the density normalization the sparsest supports win and the model returns to the twin-free level. The text gate alone loses $1.8$ thermal mAP and the intersection of the two gates $2.7$. Free logits in place of the head $f$ ($0.8$M parameters) cost $0.3$ thermal mAP, within noise, so the matched budget is a ceiling for the baselines that \method{} does not need; routing matters through which gate a unit receives, since prototypes assigned at random lose $5.3$ and one mask per modality (CSN-style~\cite{veit2017csn}) $5.8$. Other sweeps move results by about a point; a density target of $0.10$ costs $1.9$ thermal mAP and $2.2$ points of FAR, one of $0.30$ costs $1.1$ and $1.1$, and the margin needs more than one alert twin.

\begin{table}[t]
\centering
\caption{Cervical cytology retrieval (mAP, \%), clean and under staining, defocus, gamma, and codec interventions (mean over five seeds). Rows: a subset of Table~\ref{tab:main} plus frozen PLIP~\cite{huang2023plip} and CONCH~\cite{lu2024conch}; last block: linear probes with and without twin augmentations, stain normalization~\cite{macenko2009normalization}, and HED jitter on the control.}
\label{tab:cyto}
\scriptsize
\setlength{\tabcolsep}{7.6pt}
\renewcommand{\arraystretch}{0.64}
\begin{tabular}{lcccc}
\toprule
& \multicolumn{2}{c}{SIPaKMeD} & \multicolumn{2}{c}{LBC Pap smear}\\
\cmidrule(lr){2-3}\cmidrule(lr){4-5}
System & clean & shifted & clean & shifted\\
\midrule
PLIP (frozen) & 59.6 & 51.8 & 56.2 & 48.4\\
CONCH (frozen) & 65.4 & 58.3 & 61.0 & 53.9\\
Frozen backbone ($S_0$) & 64.2 & 51.0 & 60.3 & 46.8\\
\midrule
Late interaction (MaxSim) & 66.4 & 53.0 & 62.3 & 48.4\\
NAAF (retrained) & 66.8 & 53.4 & 62.6 & 48.7\\
DIAS (retrained) & 67.1 & 53.8 & 62.9 & 49.0\\
\rowcolor{ctrltint} Cross-attn + lift (control) & 67.8 & 54.6 & 63.6 & 49.7\\
Cross-attn + lift + unpaired aug. & 67.9 & 55.8 & 63.7 & 50.9\\
Cross-attn + lift + IRM & 67.5 & 56.4 & 63.3 & 51.8\\
Cross-attn + lift + DANN & 67.4 & 56.0 & 63.2 & 51.4\\
Cross-attn + lift + CAD & 68.1 & 57.3 & 63.9 & 52.6\\
\midrule
Backbone, LoRA-tuned with twins & 68.4 & 58.0 & 64.1 & 53.2\\
Cross-attn + lift + twin losses & 69.3 & 60.9 & 65.0 & 55.6\\
Dense unit cosine ($M{\equiv}\mathbf{1}$) & 68.9 & 55.6 & 64.6 & 50.7\\
Dense unit cosine + twin losses & 70.8 & 63.9 & 66.4 & 58.8\\
Sparse supports, no twins & 70.1 & 56.9 & 65.8 & 51.9\\
Sparse supports + IRM & 70.3 & 58.6 & 66.0 & 53.5\\
+ twins as augmentation & 70.4 & 60.3 & 66.1 & 55.2\\
\rowcolor{ourblue} \textbf{\method{} (full)} & \textbf{72.6} & \textbf{66.1} & \textbf{68.0} & \textbf{61.3}\\
\midrule
Cross-encoder, LoRA (all cand.) & 74.9 & 67.8 & 70.1 & 63.0\\
\midrule
Linear probe on class labels & 74.4 & 59.1 & 70.2 & 54.4\\
Linear probe + twin augmentation & 74.1 & 63.8 & 69.9 & 58.6\\
Cross-attn + lift + Macenko norm. & 67.9 & 57.0 & 63.7 & 52.1\\
Cross-attn + lift + HED colour jitter & 68.2 & 58.6 & 63.9 & 53.7\\
\bottomrule
\end{tabular}

\end{table}

\subsection{A Second Sensing Setting: Cervical Cytology}
\label{sec:cyto}
ACDC and VIRAT are free of the training editor and facility, but both still image streets and people through an RGB camera; a microscope at a screening station shares nothing with them but the problem. Its decisive evidence, a perinuclear halo or a hyperchromatic nucleus, occupies a small part of each field, and the shift between two public datasets is real. We apply the recipe unchanged, non-medical backbone included, as a transfer test of the mechanism. The datasets are SIPaKMeD~\cite{plissiti2018sipakmed}, 4{,}049 single-cell images cropped from 966 cluster images of conventional Pap smears in five classes, and the LBC Pap smear dataset~\cite{hussain2020lbc}, 963 whole-field liquid-based images at $40\times$ in four Bethesda classes from 460 patients, a different preparation, stain, and microscope. Each class, LBC's four Bethesda categories (NILM, LSIL, HSIL, SCC) included, receives three morphological descriptions composed from its published definition and is scored separately; relevance is the class label, so the task is text-prompted classification by retrieval, and classes are pooled into normal and abnormal tiers only for the cross-dataset test. Splits are 70/15/15 by cluster image for SIPaKMeD and by field for LBC, which is released without patient identifiers, so we weight the cross-dataset test, which shares no material; the within-dataset shifted test measures the invariance trained for.

On clean images (Table~\ref{tab:cyto}) \method{} gains $4.8$ mAP over the control on SIPaKMeD and $4.4$ on LBC; under the shifted test it gains $11.5$ and $11.6$ (intervals $8.1$ to $14.9$ and $6.8$ to $16.3$), of which the twins account for about nine, whereas invariance baselines, stain normalization, and HED jitter on the control recover one to four. CONCH, the strongest frozen first stage on clean fields, loses about half as much under the stain shift as the general backbone yet stays more than seven mAP below \method{} under shift; the linear probe, best within the edge budget on clean images, loses $15.3$ and $15.8$ under the shift, $10.3$ and $11.3$ when trained with the augmentations, against $6.5$ and $6.7$ for \method{}. Across datasets (trained on one, scored on the whole of the other without re-tuning; chance $50$ mAP), \method{} reaches $77.9$ mAP from SIPaKMeD to LBC and $76.4$ in reverse, against $73.0$ and $71.6$ for the control (intervals $2.6$ to $7.1$ and $3.1$ to $6.5$), $74.0$ and $72.2$ for CONCH, and $61.2$ and $63.5$ for the linear probe; the LoRA cross-encoder stays $1.2$ ahead at seconds per query. A slide of about $10^4$ fields needs $82$\,MB of cache and $88$\,ms per query on the Orin NX. Expert-reviewed descriptions, patient-level cohorts, and clinically weighted metrics are the steps toward screening use.

\section{Discussion and Conclusion}
\label{sec:disc}
A retrieval score that governs decisions in a sensing network must answer an interventional question: would the image still match if only the environment changed, and stop matching if the event did? \method{} answers it under the requirements of Section~\ref{sec:model}. The twins supply the robustness, growing with the shift (P1); the sparse supports deliver it from an 8\,KB cache within the edge budget (P3) and, within one architecture, enlarge it by about forty percent, though alone they are no more invariant than a dense scorer; and the margin lowers shifted-camera FAR by about forty percent under the same decision rule (P2).

Three limits remain: environment effects occupy $42\%$ of the coordinates, so the supports cannot exclude them entirely; at archive scale the frozen first stage bounds recall; and a single frame is a noisy witness, its margin weakly correlated with the next keyframe's and its direction ambiguous to annotators (three center frames in four). The unchanged transfer to another site and to microscopes says twins and supports are properties of matching under an unnamed environment, not of a sensor; twins over clips, a twin-trained first stage, and live multi-site deployment are next.

\section*{Acknowledgment}
The authors thank the Deanship of Scientific Research at King Khalid University (Large Group Research Project, Grant~\mbox{RGP2/601/46}) and the National Natural Science \mbox{Foundation} of China (General Program, Grant~82673960).

\renewcommand{\refname}{Bibliography}

\end{document}